\documentclass{article} 

\usepackage{amsmath}
\usepackage{amsfonts}
\usepackage{amssymb}
\usepackage{graphicx}
\usepackage{booktabs}
\usepackage{hyperref}
\usepackage{float}

\begin{document}

\title{JETO: Joint Estimation of Treatment Assignment and Outcomes for Heterogeneous Treatment Effect Analysis}


\author{Stanislav R. Kirpichenko, Andrei V. Konstantinov and Lev V. Utkin \\
Peter the Great St. Petersburg Polytechnic University \\
\texttt{\{kirpich\_sr,konstantinov\_av,utkin\_lv\}@spbstu.ru}
}
\date{}
\maketitle

\begin{abstract}
Heterogeneous treatment effect estimation seeks to characterize how the effect of a treatment varies across individuals with different covariates, despite only one potential outcome
being observed for each unit. Classical methods primarily target the
conditional average treatment effect, providing a point estimate of
treatment benefit. Generative modeling of \(p(Y\mid X,W)\) extends this view
to treatment-specific outcome distributions, but leaves the treatment
assignment mechanism outside the generative target and does not explicitly
capture structure shared between propensity and outcomes. We propose JETO,
which learns the joint conditional distribution \(p(Y,W\mid X)\) with
conditional Flow Matching, providing a treatment effect estimate, treatment-specific means,
propensity scores, and conditional outcome densities from a single model.
Across six synthetic and semi-synthetic benchmarks, JETO achieves the lowest
mean relative PEHE on four datasets. Controlled experiments show that joint
modeling exploits covariate-dependent structure shared by treatment assignment
and outcomes, while density experiments demonstrate accurate multimodal
outcome recovery and propensity estimation.
\end{abstract}

\section{Introduction}
\label{sec:introduction}

Estimating how the effect of an intervention varies across individuals is a
central problem in causal inference. Heterogeneous treatment effect (HTE)
estimation typically focuses on the conditional average treatment effect
(CATE), which describes how the expected treatment benefit changes with
observed covariates. Most existing estimators target this quantity through
treatment-specific response surfaces, direct treatment-effect regression, or
nuisance-adjusted objectives. Although effective for point estimation, such
approaches do not generally characterize the full treatment-specific outcome
distributions.

Recent generative methods extend HTE estimation beyond conditional means.
DiffPO uses conditional diffusion models to learn potential-outcome
distributions \cite{ma2024diffpo}, while PO-Flow adopts a flow-based
generative formulation \cite{wu2026flow}. Both model
\(p(Y\mid X,W)\), treating the observed treatment assignment as a
conditioning variable. This provides access to treatment-specific outcome
distributions, but leaves the treatment-assignment mechanism outside the
generative target.

We propose JETO, a conditional generative model that instead learns the joint
observational distribution
\begin{equation}
p(Y,W\mid X).
\end{equation}
Treatment assignment is therefore generated jointly with the observed
outcome rather than supplied only as an external condition. From the learned
distribution, a single model provides treatment-specific conditional means,
CATE estimates, treatment propensities, and conditional outcome densities.
We instantiate JETO using conditional Flow Matching, jointly transporting a
continuous treatment--outcome representation while conditioning on observed
covariates.

Modeling \(p(W\mid X)\) is not required for identification of CATE under the
standard assumptions considered in this work. Instead, its role is
representational: the treatment-assignment objective provides an additional
learning signal about how treatment varies across the covariate space. This
signal may be useful when the assignment mechanism and outcome distribution
contain related covariate-dependent structure, but it need not improve
estimation in every data-generating setting. We examine this distinction
through matched synthetic benchmarks and an architecture-controlled
comparison between joint modeling of \(p(Y,W\mid X)\) and conditional
modeling of \(p(Y\mid X,W)\).

Our main contributions are:
\begin{itemize}
\item We introduce JETO, a generative model for HTE analysis that
jointly models treatment assignment and outcome through
\(p(Y,W\mid X)\), providing treatment effects, conditional outcome
distributions, and propensity scores from a single fitted model.

\item Across six synthetic and semi-synthetic benchmarks, JETO remains
competitive with established HTE estimators and recent generative
approaches, achieving the lowest mean relative PEHE on four datasets.

\item Through an architecture-matched joint-versus-conditional comparison,
we show that joint modeling improves CATE estimation when treatment
assignment and outcome modality share covariate-dependent structure.
Complementary gradient diagnostics indicate that the treatment and outcome
objectives provide largely distinct, similarly scaled optimization signals
without persistent strong interference.

\item We demonstrate that JETO recovers information beyond point treatment
effects. It captures multimodal treatment-specific outcome densities,
achieves lower conditional-density KL divergence than PO-Flow in the
considered density-recovery experiment, and provides consistent propensity
estimates through both Monte Carlo sampling and direct density integration.

\end{itemize}

\section{Related Work}
\label{sec:related_work}

\paragraph{CATE estimation and neural representations.}
A broad class of heterogeneous treatment effect estimators reduces CATE
estimation to supervised-learning problems involving treatment-specific
response surfaces, treatment effects, or transformed outcomes. The S- and
T-learners estimate conditional mean outcomes, the X-learner combines imputed
treatment effects, and the R- and doubly robust learners use residualized or
pseudo-outcome objectives to reduce sensitivity to nuisance estimation
\cite{kunzel2019metalearners,nie2021quasioracle,kennedy2023doublyrobust}.
Neural approaches additionally learn representations shared across treatment
groups. TARNet uses a common representation followed by treatment-specific
outcome heads, while CFR encourages balance between treated and control
representations \cite{shalit2017ite}. Dragonnet supplements the outcome heads
with propensity prediction and targeted regularization
\cite{shi2019adapting}. These methods demonstrate that treatment and outcome
objectives can benefit from shared representations, but primarily target
conditional means or CATE rather than the joint treatment--outcome
distribution.

\paragraph{Generative models for treatment effects.}
Generative approaches provide access to richer outcome distributions. GANITE
uses adversarial learning to impute potential outcomes
\cite{yoon2018ganite}, whereas CEVAE introduces latent variables to model
treatment assignment, outcomes, and unobserved confounding
\cite{louizos2017cevae}.
Outside HTE, SDPM jointly models event time and censoring status,
\(p(T,\delta\mid X)\), using diffusion with a continuous representation of the
binary indicator, providing a related precedent for joint generative modeling
of continuous and binary targets \cite{kirpichenko2026sdpm}.

More recently, DiffPO applies conditional diffusion
to treatment-specific potential-outcome distributions
\cite{ma2024diffpo}, and PO-Flow uses a flow-based generator for the same
factorization \cite{wu2026flow}. Both learn \(p(Y\mid X,W)\), treating
treatment assignment as a conditioning variable. JETO is most closely related
to these methods but instead learns \(p(Y,W\mid X)\), representing the
assignment mechanism and treatment-specific outcome distributions within a
single generative model.

\paragraph{Flow Matching.}
Flow Matching learns a time-dependent velocity field that transports a simple
reference distribution toward the data distribution without simulating the
generative process during training \cite{lipman2023flowmatching}. Conditional
Flow Matching extends this construction to conditional probability paths,
making it suitable for generative regression conditioned on observed
covariates \cite{tong2024improving}. JETO applies conditional Flow Matching
to the joint treatment--outcome target. In addition to sampling, the resulting
continuous flow permits density evaluation through the instantaneous
change-of-variables formula, which enables direct analysis of
treatment-specific outcome densities and treatment propensity.

\section{Heterogeneous Treatment Effect Estimation}
\label{sec:hte}

Let \(X\in\mathcal{X}\) denote observed pre-treatment covariates,
\(W\in\{0,1\}\) a binary treatment assignment, and \(Y\) the observed
outcome. Under the potential-outcomes framework \cite{rubin1974causal},
each unit has potential outcomes \(Y(0)\) and \(Y(1)\), of which only
\(Y=Y(W)\) is observed. We define the treatment-specific conditional means as
\(\mu_w(x)=\mathbb{E}[Y(w)\mid X=x]\), \(w\in\{0,1\}\), and the conditional
average treatment effect as
\(\tau(x)=\mu_1(x)-\mu_0(x)\).

Identification from observational data requires consistency, conditional
exchangeability, and positivity
\cite{rosenbaum1983propensity,imbens2015causal}. Specifically, we assume
\(Y=Y(W)\),
\(\{Y(0),Y(1)\}\perp W\mid X\), and
\(0<P(W=1\mid X=x)<1\) over the population of interest. Under these
assumptions, the response surfaces are identified by
\(\mu_w(x)=\mathbb{E}[Y\mid X=x,W=w]\).

The observed data also define the treatment propensity
\(e(x)=P(W=1\mid X=x)\). Both the treatment-specific outcome distributions
and the assignment mechanism are contained in the conditional joint
distribution
\begin{equation}
p(Y,W\mid X)
=
p(Y\mid X,W)\,p(W\mid X).
\label{eq:joint_factorization}
\end{equation}
A model of this distribution therefore represents the quantities required
for CATE estimation together with the treatment-assignment mechanism,
motivating the joint generative formulation introduced next.

\section{JETO}
\label{sec:jeto}

JETO is a conditional generative model that learns the joint observational
distribution \(p(Y,W\mid X)\). Unlike generative HTE methods that model
\(p(Y\mid X,W)\) with treatment supplied as a condition, JETO includes \(W\)
in the generated target and represents treatment assignment and outcome
within a single generative process.

Under the identification assumptions of Section~\ref{sec:hte}, conditioning
the learned distribution on \(W=w\) provides the treatment-specific outcome
distribution, while marginalization over \(Y\) provides the treatment
propensity. Denoting the learned distribution by \(\hat p\), JETO estimates
\begin{align}
\hat e(x)
    &=
    \int \hat p(y,1\mid x)\,dy,
    \\
    \hat\mu_w(x)
    &=
    \mathbb{E}_{\hat p}[Y\mid X=x,W=w],
    \ w\in\{0,1\},
    \\
    \hat\tau(x)
    &=
    \hat\mu_1(x)-\hat\mu_0(x).
\end{align}
Thus, a single fitted model provides propensity scores, treatment-specific
conditional means, CATE estimates, and conditional outcome densities. We
implement this joint representation using conditional Flow Matching.

\subsection{Conditional Flow Matching}

JETO represents the transformed treatment--outcome target as
\(Z_1=(\widetilde Y,\widetilde W)^\top\in\mathbb{R}^2\) and uses the standard
linear Flow Matching construction
\cite{lipman2023flowmatching,tong2024improving}. 
Given an independent source
sample \(Z_0\sim\mathcal{N}(\mathbf{0},\mathbf{I})\) and
\(t\sim\mathcal{U}(0,1)\), the interpolation path is
\(Z_t=(1-t)Z_0+tZ_1\), with target velocity \(Z_1-Z_0\). A conditional vector
field \(v_\theta(z,t,x)\) is trained by minimizing
\begin{equation}
    \mathcal{L}_{\mathrm{FM}}(\theta)
    =
    \mathbb{E}_{X,Z_0,Z_1,t}
    \left[
        \left\|
            v_\theta(Z_t,t,X) - (Z_1-Z_0)
        \right\|_2^2
    \right].
    \label{eq:fm_loss}
\end{equation}

At inference, source samples are transported from \(t=0\) to \(t=1\) by
solving \(dZ_t/dt=v_\theta(Z_t,t,x)\), producing joint samples from the
learned treatment--outcome distribution conditional on \(X=x\).

\subsection{Implementation Details}
\label{sec:implementation_details}

\paragraph{Treatment representation and Monte Carlo estimation.}
In the main experiments, treatment assignment is encoded symmetrically as
$\widetilde{W}=2W-1\in \{-1,1\}$. The generated treatment coordinate is decoded
by its sign, such that $\hat{w}^{(k)}=\mathbf{1}[\widetilde{w}^{(k)}>0]$.
Given $K$ joint samples $\{(y^{(k)},\widetilde{w}^{(k)})\}_{k=1}^{K}$
conditional on $X=x$, JETO estimates
\begin{align}
\hat{e}(x)_{\mathrm{MC}} &  =\frac{1}{K}\sum_{k=1}^{K}\hat{w}^{(k)},\\
\hat{\mu}_{w}(x) &  =\frac{\sum_{k=1}^{K}\mathbf{1}[\hat{w}^{(k)}=w]\,y^{(k)}%
}{\sum_{k=1}^{K}\mathbf{1}[\hat{w}^{(k)}=w]},\ w\in \{0,1\},\\
\hat{\tau}(x) &  =\hat{\mu}_{1}(x)-\hat{\mu}_{0}(x).\label{eq:mc_estimates}%
\end{align}

\paragraph{Continuous relaxation and density evaluation.}
The deterministic treatment codes form a singular distribution along the
treatment coordinate and therefore do not permit direct continuous-density
evaluation. For density-based analyses, we instead use the Gaussian
relaxation
\begin{equation}
\widetilde W\mid W=w
\sim
\mathcal{N}(2w-1,\sigma_W^2),
\ \sigma_W=0.2.
\label{eq:treatment_relaxation}
\end{equation}
The corresponding joint density \(\hat p(y,\widetilde w\mid x)\) is evaluated
through the continuous-time change-of-variables relation,
\begin{equation}
\log \hat p(z_1\mid x)
=
\log p_0(z_0)
-
\int_0^1
\nabla_z\cdot v_\theta(z_t,t,x)\,dt,
\label{eq:flow_density}
\end{equation}
where \(p_0\) is the standard Gaussian source density.

Let \(A_0=(-\infty,0]\) and \(A_1=(0,\infty)\) denote the regions associated
with the two treatment classes. Marginalizing the relaxed coordinate gives
\begin{equation}
d_w(y\mid x)
=
\int_{A_w}
\hat p(y,\widetilde w\mid x)\,d\widetilde w,
\ M_w(x)
=
\int d_w(y\mid x)\,dy.
\label{eq:class_density_mass}
\end{equation}
The treatment-specific conditional density and propensity estimate are then
\begin{equation}
\hat p(y\mid x,W=w)
=
\frac{d_w(y\mid x)}{M_w(x)},
\ \hat e_{\mathrm{int}}(x)
=
\frac{M_1(x)}{M_0(x)+M_1(x)}.
\label{eq:density_based_estimates}
\end{equation}
The normalization by \(M_0(x)+M_1(x)\) also compensates for probability mass
omitted when the integrals are evaluated over finite numerical bounds.

\paragraph{Architecture and numerical inference.}
The vector field is parameterized by a fully connected neural network using
Fourier features for the covariates and an embedding of flow time. Outcomes
are standardized using the training-set mean and standard deviation,
\(\widetilde Y=(Y-\overline Y)/\mathrm{std}(Y)\), and generated values are transformed
back to the original scale before estimation. The learned flow is integrated
with the classical fourth-order Runge--Kutta method. Final inference uses ten
integration steps and \(K=2048\) joint samples per covariate vector; validation
and early stopping use three steps and \(K=512\) samples to reduce repeated
computational cost. Additional architectural choices and hyperparameter
search spaces are reported in Appendix~\ref{app:hyperparameters}.

Figure~\ref{fig:jeto} summarizes the JETO inference procedure, from numerical
integration of the learned flow to the estimation of treatment-specific
outcome quantities from generated joint samples.

\begin{figure}[h]
    \centering
    \includegraphics[width=\linewidth]{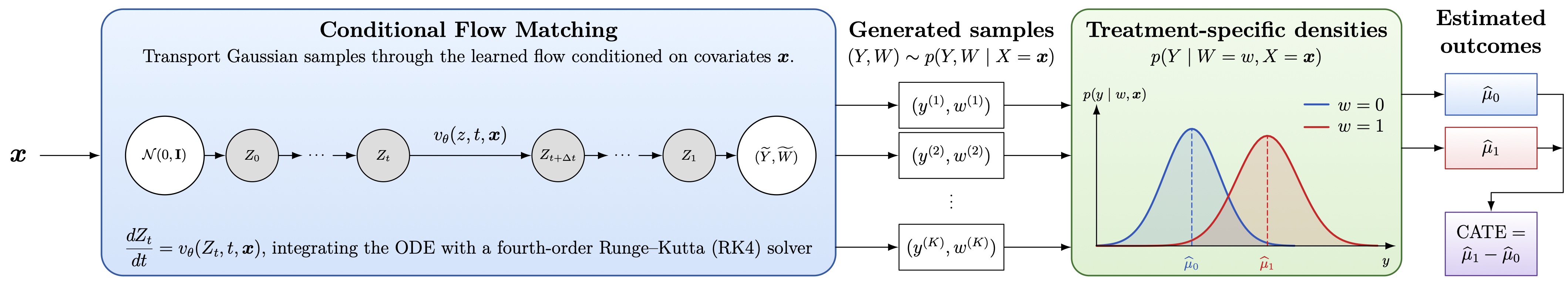}
    \caption{JETO inference. Given covariates \(x\), the learned flow generates joint treatment--outcome samples. Grouping them by treatment yields treatment-specific outcome distributions, conditional means, and the CATE estimate.}
    \label{fig:jeto}
\end{figure}

\section{Experimental Methodology}

\subsection{Evaluation Metrics}
\label{sec:evaluation_metrics}

We evaluate CATE estimation primarily using relative Precision in Estimation
of Heterogeneous Effect (rPEHE),
\begin{equation}
    \mathrm{rPEHE}
    =
    \frac{
        \sqrt{
            \frac{1}{n}
            \sum_{i=1}^{n}
            \left(
                \hat\tau(x_i)-\tau(x_i)
            \right)^2
        }
    }{
        \sqrt{
            \frac{1}{n}
            \sum_{i=1}^{n}
            \tau(x_i)^2
        }
    }.
    \label{eq:rpehe}
\end{equation}
Unlike absolute PEHE, rPEHE is invariant to a common multiplicative rescaling
of the outcomes and therefore permits more meaningful aggregation across
data-generating realizations with different treatment-effect scales.

As secondary diagnostics, we evaluate reconstruction of the
treatment-specific conditional means using PO-RMSE and propensity estimation
using
\(\mathrm{RMSE}_e=
\sqrt{\frac{1}{n}\sum_{i=1}^{n}[\hat e(x_i)-e(x_i)]^2}\).
Complete definitions and PO-RMSE results are reported in
Appendix~\ref{app:additional_metrics}.

\subsection{Baseline Methods}
\label{sec:baselines}

We compare JETO with five established meta-learners, a neural latent-variable
model, and two generative potential-outcome methods. The meta-learning
baselines comprise the S-, T-, and X-learners
\cite{kunzel2019metalearners}, the R-learner
\cite{nie2021quasioracle}, and the doubly robust learner
\cite{kennedy2023doublyrobust}. All were implemented using CausalML
\cite{chen2020causalml}, with XGBoost used as the common regression model.
We additionally include CEVAE \cite{louizos2017cevae} as a neural
latent-variable baseline.

The closest generative comparisons are DiffPO
\cite{ma2024diffpo} and PO-Flow \cite{wu2026flow}, which learn
treatment-specific outcome distributions conditional on \(X\) and \(W\).
For both methods, we use the publicly released implementations provided by
the authors.

Each method is tuned independently using the same Optuna trial budget.
Comparable search ranges are used where parameters have analogous roles,
while method-specific architectural and training choices from the released
implementations are retained. Complete search spaces and implementation
settings are reported in Appendix~\ref{app:hyperparameters_spaces}.

\subsection{Datasets}
\label{sec:datasets}

We evaluate all methods on six synthetic and semi-synthetic benchmarks. IHDP
\cite{hill2011bayesian} and ACIC 2016 \cite{dorie2019automated} combine real
covariates with simulated treatment assignments and outcomes; we use
100 realizations of each. We additionally consider Setups B and D of Nie and
Wager \cite{nie2021quasioracle}, generated using CausalML
\cite{chen2020causalml} and denoted \textbf{NW-B} and \textbf{NW-D}.
NW-B uses randomized treatment with \(e(x)=0.5\), whereas NW-D combines a
nonconstant propensity score with distinct nonlinear response surfaces.

To evaluate distributional modeling, we introduce two matched
Gaussian-mixture benchmarks, denoted \textbf{GM-I} and \textbf{GM-P}. Both
use Gaussian covariates, nonlinear response surfaces constructed from random
Fourier features, covariate-dependent treatment assignment, and bimodal
potential-outcome distributions. They differ only in the probabilities of
the outcome-mixture components:
\begin{equation}
    \big(\pi_0(x),\ \pi_1(x)\big)
    =
    \begin{cases}
        \big(\frac{1}{2},\ \frac{1}{2}\big),
        & \text{GM-I},\\[4pt]
        \big(
            \sigma(-\alpha),\
            \sigma\!(
                \alpha+\rho\,\operatorname{logit}e(x)
            )
        \big),
        & \text{GM-P}.
    \end{cases}
    \label{eq:gm_comparison}
\end{equation}
Thus, GM-I provides a control setting in which outcome modality is independent
of treatment propensity, whereas GM-P links the treated-outcome mixture
weight to the assignment mechanism. This matched design isolates whether
joint modeling benefits from shared covariate-dependent structure between
treatment assignment and outcome modality. The construction does not
introduce unobserved confounding because treatment remains independent of
potential outcomes conditional on \(X\). Both datasets use \(n=1000\)
observations and \(p=10\) covariates. Complete data-generating processes and
parameter settings are provided in Appendix~\ref{app:datasets}.

\subsection{Evaluation Protocol}
\label{sec:experimental_protocol}

Each method was tuned independently for each dataset using 100 Optuna TPE
trials on a dedicated realization excluded from final evaluation. The selected
configuration was then fixed and evaluated on the remaining 99 IHDP and ACIC
realizations and on 20 independently generated realizations of each synthetic
dataset. Performance was measured exclusively on stratified held-out test
sets. Flow- and diffusion-based models used the same total inference budget of
\(K=2048\) samples per covariate vector. Complete data-splitting,
cross-validation, early-stopping, and hyperparameter-search details are
reported in Appendix~\ref{app:hyperparameters}.

\subsection{Additional Studies}
\label{sec:additional_studies}

Beyond the benchmark comparison, we examine when joint modeling is beneficial
and whether JETO recovers distributional quantities beyond conditional means.

For conditional-density evaluation, we use GM-P with increased mixture
separation \(\Delta=1.2\), producing clearly distinguishable modes while
retaining the original response surfaces and propensity mechanism. JETO uses
the continuous treatment relaxation and density-integration procedure
described in Section~\ref{sec:implementation_details}. We compare it with
PO-Flow, which uses the same generative process but models
\(p(Y\mid X,W)\) rather than \(p(Y,W\mid X)\).

Qualitative recovery is evaluated at three representative covariate vectors
with propensity scores close to \(0.1\), \(0.5\), and \(0.9\). Quantitative
evaluation uses 100 independently sampled covariate vectors from each of
three regions:
\(e(x)\in[0.05,0.15]\), \(e(x)\in[0.45,0.55]\), and
\(e(x)\in[0.85,0.95]\). Density accuracy is measured by
\(D_{\mathrm{KL}}(p_{\mathrm{true}}\Vert\hat p)\), computed separately for
each treatment arm. We additionally evaluate propensity recovery using both
Monte Carlo sampling and direct integration of the learned joint density.

Further studies compare JETO with an architecture-matched conditional variant,
analyze the cosine similarity and relative magnitudes of the outcome and
treatment gradients, examine sensitivity to the Monte Carlo budget and ODE
solver, and compare Flow Matching with a diffusion implementation of the same
joint model. Complete protocols and results for these studies are provided in
Appendix~\ref{app:additional_studies}.

\section{Results}

\subsection{Benchmark Comparison}
\label{sec:benchmark_results}

Table~\ref{tab:rpehe-comparison} compares CATE estimation accuracy across
the six benchmarks. JETO achieves the lowest mean rPEHE on IHDP, GM-I,
GM-P, and NW-D. The X-learner performs best on ACIC, while the R-learner
obtains the lowest error on NW-B.

\begin{table}[h]
\centering
\caption{Comparison of rPEHE across datasets. Values are reported as means with standard deviations over experimental repetitions; the best mean for each dataset is shown in bold. An asterisk denotes a statistically significant difference from the best-mean method within the same dataset according to a two-sided paired Wilcoxon signed-rank test with Holm correction across methods ($p_{\mathrm{adj}} < 0.05$).}
\label{tab:rpehe-comparison}
{\setlength{\tabcolsep}{4pt}%
\footnotesize
\begin{tabular}{lcccccc}
\toprule
Method & IHDP & ACIC & GM-I & GM-P & NW-B & NW-D \\
\midrule
JETO & \textbf{0.155}{\scriptsize$\pm$0.057} & 0.218$^{*}${\scriptsize$\pm$0.091} & \textbf{0.534}{\scriptsize$\pm$0.038} & \textbf{0.635}{\scriptsize$\pm$0.053} & 0.420$^{*}${\scriptsize$\pm$0.119} & \textbf{0.387}{\scriptsize$\pm$0.054} \\
PO-Flow & 0.255$^{*}${\scriptsize$\pm$0.135} & 0.231$^{*}${\scriptsize$\pm$0.079} & 0.576$^{*}${\scriptsize$\pm$0.073} & 0.682$^{*}${\scriptsize$\pm$0.061} & 0.374{\scriptsize$\pm$0.058} & 0.391{\scriptsize$\pm$0.028} \\
DiffPO & 0.753$^{*}${\scriptsize$\pm$0.300} & 0.557$^{*}${\scriptsize$\pm$0.272} & 2.513$^{*}${\scriptsize$\pm$3.100} & 3.361$^{*}${\scriptsize$\pm$2.563} & 1.491$^{*}${\scriptsize$\pm$1.275} & 1.744$^{*}${\scriptsize$\pm$1.139} \\
CEVAE & 0.330$^{*}${\scriptsize$\pm$0.159} & 0.572$^{*}${\scriptsize$\pm$0.179} & 0.602$^{*}${\scriptsize$\pm$0.056} & 0.744$^{*}${\scriptsize$\pm$0.058} & 0.357{\scriptsize$\pm$0.064} & 0.592$^{*}${\scriptsize$\pm$0.073} \\
T-Learner & 0.232$^{*}${\scriptsize$\pm$0.135} & 0.184$^{*}${\scriptsize$\pm$0.098} & 0.572$^{*}${\scriptsize$\pm$0.034} & 0.668$^{*}${\scriptsize$\pm$0.036} & 0.388$^{*}${\scriptsize$\pm$0.040} & 0.492$^{*}${\scriptsize$\pm$0.044} \\
S-Learner & 0.311$^{*}${\scriptsize$\pm$0.190} & 0.242$^{*}${\scriptsize$\pm$0.082} & 0.588$^{*}${\scriptsize$\pm$0.029} & 0.787$^{*}${\scriptsize$\pm$0.024} & 0.465$^{*}${\scriptsize$\pm$0.043} & 0.719$^{*}${\scriptsize$\pm$0.065} \\
X-Learner & 0.300$^{*}${\scriptsize$\pm$0.157} & \textbf{0.142}{\scriptsize$\pm$0.076} & 0.550$^{*}${\scriptsize$\pm$0.046} & 0.665$^{*}${\scriptsize$\pm$0.039} & 0.335{\scriptsize$\pm$0.045} & 0.549$^{*}${\scriptsize$\pm$0.043} \\
R-Learner & 0.334$^{*}${\scriptsize$\pm$0.182} & 0.189$^{*}${\scriptsize$\pm$0.087} & 0.603$^{*}${\scriptsize$\pm$0.038} & 0.679$^{*}${\scriptsize$\pm$0.039} & \textbf{0.331}{\scriptsize$\pm$0.051} & 0.575$^{*}${\scriptsize$\pm$0.054} \\
DR-Learner & 0.224$^{*}${\scriptsize$\pm$0.114} & 0.223$^{*}${\scriptsize$\pm$0.103} & 0.576$^{*}${\scriptsize$\pm$0.037} & 0.756$^{*}${\scriptsize$\pm$0.046} & 0.394$^{*}${\scriptsize$\pm$0.049} & 0.611$^{*}${\scriptsize$\pm$0.060} \\
\bottomrule
\end{tabular}
}
\end{table}

JETO's largest advantage is on IHDP: its mean rPEHE is \(0.155\), compared
with \(0.224\) for the next-best method, the DR-learner. It also leads on
both Gaussian-mixture benchmarks. On GM-I and GM-P, JETO obtains rPEHE
values of \(0.534\) and \(0.635\), respectively, compared with \(0.550\)
and \(0.665\) for the strongest competing methods. On these three datasets,
all other methods differ significantly from JETO under the paired tests
reported in Table~\ref{tab:rpehe-comparison}.

The result on NW-D is closer: JETO obtains \(0.387\) and PO-Flow obtains
\(0.391\), without a significant difference between them. On ACIC, the
X-learner achieves the lowest rPEHE of \(0.142\), compared with \(0.218\)
for JETO. NW-B is the least favorable setting for JETO: its mean rPEHE
rises to \(0.420\) with substantial variability, while the R-learner
achieves \(0.331\). DiffPO exhibits larger mean errors and variability
than the other methods across the evaluated datasets.

Response-surface reconstruction provides a complementary perspective.
The PO-RMSE results in Appendix~\ref{app:additional_metrics},
Table~\ref{tab:po-rmse-comparison}, favor JETO on IHDP, GM-I, and GM-P,
but favor PO-Flow on NW-B and NW-D. Thus, the benchmark results support
competitive CATE estimation by JETO while also showing that its advantage
depends on the data-generating setting.

\subsection{Joint versus Conditional Modeling}
\label{sec:joint_vs_conditional}

To isolate the effect of including treatment assignment in the generated
target, we compare JETO with an architecture-matched variant that models
\(p(Y\mid X,W)\). Both variants use comparable capacity and the same total
Monte Carlo budget. The experiment uses 20 paired realizations of each
Gaussian-mixture benchmark, separate from those in the main comparison;
further details are given in Appendix~\ref{app:joint_vs_conditional}.

\begin{table}[h]
\centering
\caption{Joint versus conditional modeling on the Gaussian-mixture
benchmarks. Paired differences are conditional minus joint rPEHE; positive
values favor joint modeling.}
\label{tab:joint_cond_rpehe}
{\setlength{\tabcolsep}{4pt}%
\begin{tabular}{lcccc}
\toprule
Dataset &
Joint JETO &
Conditional JETO &
Mean paired difference &
Paired difference 95\% CI \\
\midrule
GM-I &
0.5086 &
\textbf{0.4906} &
-0.0179 &
[-0.0393,\;0.0034] \\
GM-P &
\textbf{0.5834} &
0.6273 &
\textbf{0.0440} &
[0.0180,\;0.0699] \\
\bottomrule
\end{tabular}
}
\end{table}

On GM-I, where outcome-mixture weights are independent of treatment
propensity, the conditional variant obtains a slightly lower mean rPEHE,
but the confidence interval for the paired difference includes zero. On GM-P, where the treated-outcome mixture weight depends on propensity,
the conditional model obtains a mean rPEHE of \(0.6273\), approximately
\(7.5\%\) higher than the \(0.5834\) achieved by joint JETO. The paired difference is positive,
with a 95\% confidence interval of \([0.0180,0.0699]\).

The two formulations have similar errors when estimating \(\mu_0(x)\) and
\(\mu_1(x)\) individually (Appendix~\ref{app:joint_vs_conditional},
Table~\ref{tab:joint_cond_mu}). The GM-P improvement therefore does not
reflect a uniform reduction in both response-surface errors; it arises
when their estimates are combined to form CATE. Together, the GM-I and
GM-P results indicate that the additional treatment-assignment objective
can improve CATE estimation when assignment and outcome modality share
covariate-dependent structure, without implying an advantage in every
setting.

\subsection{Conditional Density and Propensity Recovery}
\label{sec:density_results}

We next assess whether JETO recovers the shape of the treatment-specific
outcome distributions and the treatment propensity. As described in
Section~\ref{sec:additional_studies}, this experiment uses GM-P with increased
mixture separation \(\Delta=1.2\). JETO is trained with the continuous
treatment relaxation, and its conditional densities and propensity are
computed from the learned joint density using the integration procedure in
Section~\ref{sec:implementation_details}. For density recovery, we compare
JETO with PO-Flow at low, intermediate, and high propensity.

\begin{figure}[h]
    \centering
    \includegraphics[width=\linewidth]{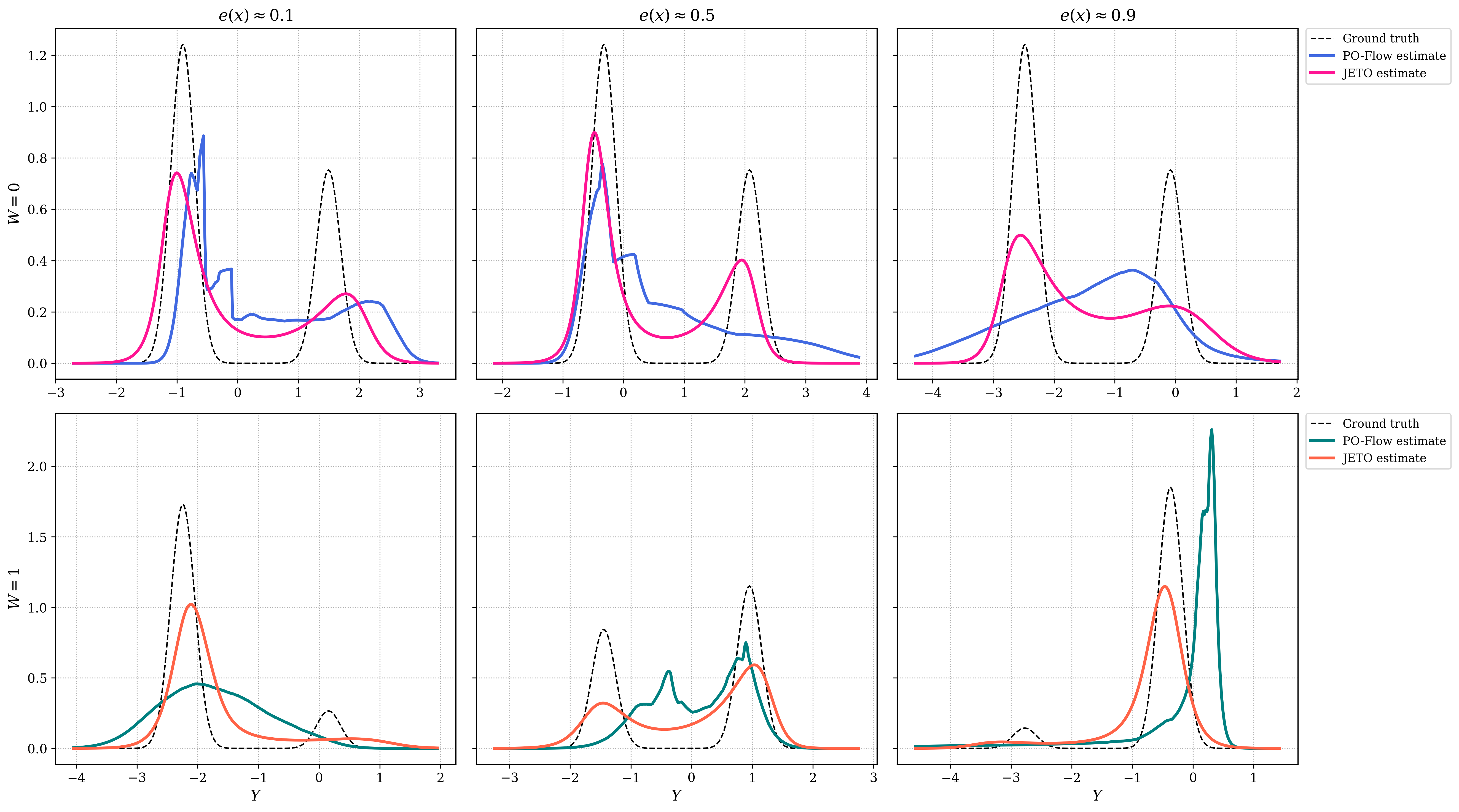}
    \caption{Treatment-specific conditional outcome densities on GM-P at
    representative covariate vectors with \(e(x)\approx0.1\), \(0.5\), and
    \(0.9\). The upper row shows \(W=0\) and the lower row \(W=1\).
    Dashed curves are the ground-truth Gaussian-mixture densities; solid
    curves are the densities estimated by JETO and PO-Flow.}
    \label{fig:density_recovery}
\end{figure}

Figure~\ref{fig:density_recovery} shows the conditional outcome densities at
three representative covariate vectors. Both methods recover multimodal
structure, but JETO more closely tracks the locations and relative heights of
the ground-truth modes in most panels. JETO also smooths some of the narrower
components; neither method reproduces the target densities exactly.

The quantitative comparison uses 100 covariate vectors in each propensity
region. Table~\ref{tab:density_kl} reports the KL divergence from the true
conditional density to each learned density, separately for the two treatment
arms. JETO has a lower mean KL divergence in all six region--arm comparisons.
The difference is smallest for the treated arm in the high-propensity region,
where the values are \(0.607\) and \(0.622\).

\begin{table}[h]
\centering
\caption{Conditional-density recovery on GM-P measured by
\(D_{\mathrm{KL}}(p_{\mathrm{true}}\Vert\hat p)\). Entries are mean
\(\pm\) standard deviation across covariate vectors; lower is better.}
\label{tab:density_kl}
\small
\begin{tabular}{lcccccc}
\toprule
& \multicolumn{3}{c}{\(W=0\)} & \multicolumn{3}{c}{\(W=1\)} \\
\cmidrule(lr){2-4}
\cmidrule(lr){5-7}
Method & Low & Middle & High & Low & Middle & High \\
\midrule
JETO &
\textbf{0.759} {\scriptsize $\pm$ 0.048} &
\textbf{0.729} {\scriptsize $\pm$ 0.055} &
\textbf{0.771} {\scriptsize $\pm$ 0.057} &
\textbf{0.810} {\scriptsize $\pm$ 0.056} &
\textbf{0.770} {\scriptsize $\pm$ 0.043} &
\textbf{0.607} {\scriptsize $\pm$ 0.071} \\
PO-Flow &
1.075 {\scriptsize $\pm$ 0.085} &
1.059 {\scriptsize $\pm$ 0.096} &
1.160 {\scriptsize $\pm$ 0.090} &
1.219 {\scriptsize $\pm$ 0.043} &
1.079 {\scriptsize $\pm$ 0.065} &
0.622 {\scriptsize $\pm$ 0.052} \\
\bottomrule
\end{tabular}
\end{table}

The low-overlap regions are particularly informative. For the minority
treatment arms, JETO obtains a KL divergence of \(0.810\) versus \(1.219\)
for treated outcomes when \(e(x)\approx0.1\), and \(0.771\) versus \(1.160\)
for control outcomes when \(e(x)\approx0.9\). These results show a density
recovery advantage in settings where observations from the corresponding arm
are relatively scarce.

The relaxed JETO model also recovers treatment propensity: density integration
and Monte Carlo sampling yield similar errors across all three regions
(Appendix~\ref{app:propensity_recovery}).

\section{Discussion}
\label{sec:discussion}

JETO learns \(p(Y,W\mid X)\) and thus supports estimation of CATE,
treatment-specific outcome distributions, and propensity from a joint
generative model. It achieves the lowest mean rPEHE on four of six benchmarks,
but the results on ACIC and NW-B show that joint modeling does not guarantee
the best CATE estimate. In NW-B, treatment is randomized with \(e(x)=0.5\),
so the assignment mechanism provides no covariate-dependent signal. This is
consistent with the view that modeling treatment assignment is most useful
when its structure is related to the outcome distribution, although the
benchmark comparison alone cannot establish that mechanism.

The matched GM-I/GM-P comparison addresses this question more directly. In
GM-I, where mixture weights are independent of propensity, joint and
conditional models perform similarly. In GM-P, where the treated-outcome
mixture weight depends on propensity, the conditional model has approximately
\(7.5\%\) higher rPEHE than joint JETO. Errors in the individual response
surfaces are similar, suggesting that the gain concerns how their estimates
combine into CATE. Conditional models can learn the relevant dependence from
\(X\); the joint objective additionally supplies an explicit assignment
signal. These controlled results support a benefit of that signal in the
considered setting, without implying a universal advantage.

This distinction concerns estimation from finite samples, not causal
identification. Under exchangeability and positivity, both models can in
principle recover CATE from \(p(Y\mid X,W)\); learning propensity is not a
prerequisite. In GM-P, however, the same observed covariates determine
assignment probabilities and the mixture weights of treated outcomes. The
joint objective repeatedly exposes the network to that shared structure
through both generated coordinates. Similar RMSE for the individual
response surfaces does not preclude a CATE gain: the error of their
difference also depends on how the two estimation errors vary together.
The paired experiment demonstrates a gain in this constructed setting;
whether the same inductive bias helps in other observational distributions
remains an empirical question.

The density experiment examines a separate strength of the generative
formulation. With a continuous treatment relaxation, JETO recovers the main
modes of the GM-P outcome distributions and has lower mean conditional-density
KL divergence than PO-Flow in all six evaluated region--arm combinations.
The advantage persists for minority treatment arms: KL divergence is
\(0.810\) versus \(1.219\) for treated outcomes at \(e(x)\approx0.1\), and
\(0.771\) versus \(1.160\) for control outcomes at \(e(x)\approx0.9\).
This is consistent with the assignment signal aiding density estimation
where observations from the corresponding arm are scarce. Monte Carlo and
density integration yield similar propensity errors
(Appendix~\ref{app:propensity_recovery}). These distributional findings
concern the relaxed treatment variant; the main CATE benchmarks use hard
treatment codes.

Additional diagnostics clarify the implementation. Outcome and treatment
gradients are largely near-orthogonal and similarly scaled, indicating a
distinct assignment signal without persistent strong interference
(Appendix~\ref{app:gradient_analysis}). Under the matched budgets studied,
Flow Matching yields more stable hyperparameter search and lower final rPEHE
than the diffusion variant (Appendix~\ref{app:fm_vs_diffusion}). Inference
ablations support the use of \(K=2048\) samples and ten RK4 steps
(Appendix~\ref{app:mc_solver_ablation}).

\paragraph{Limitations.}
True CATE and conditional outcome densities are unavailable for direct
validation in observational applications, so the evidence here relies on
synthetic and semi-synthetic benchmarks. The controlled link between
propensity and outcome modality in GM-P may not reflect the structure of a
particular application. JETO requires ODE integration and Monte Carlo
sampling at inference; rare treatment arms can require more samples for
precise conditional means. Future work should assess distributional treatment
effects in applied settings and reduce inference cost, especially under
limited treatment overlap.

\section{Conclusion}

JETO uses conditional Flow Matching to model treatment assignment and
outcome jointly. It achieves the lowest mean rPEHE on four of six
benchmarks, and a matched comparison shows an advantage over conditional
outcome generation when propensity and outcome modality share
covariate-dependent structure. Joint generation also helps where data is
scarce: in minority treatment arms under limited overlap, JETO lowers the
treated-arm conditional-density KL on GM-P from $1.219$ (PO-Flow) to
$0.810$ at $e(x) \approx 0.1$, with a matching gain in the control arm at
$e(x) \approx 0.9$ ($0.771$ vs.\ $1.160$). Gradient diagnostics show that
outcome and assignment gradients remain near-orthogonal and similarly
scaled during training (Appendix~\ref{app:gradient_analysis}), so the
assignment objective acts as an independent, non-conflicting
regularization signal. Together with the matched
joint-versus-conditional comparison (Section~\ref{sec:joint_vs_conditional}), these findings establish joint generation as a
viable approach to heterogeneous treatment effect analysis, with limited
overlap and shared assignment--outcome structure as the regime where its
benefit is realized.

\bibliography{2027_JETO}
\bibliographystyle{unsrt}

\appendix
\section{Experimental Protocol and Hyperparameter Search Spaces}
\label{app:hyperparameters}
\subsection{Hyperparameter Selection}

Hyperparameters were selected independently for every method and dataset
using a single dedicated realization excluded from all subsequent evaluation.
Optimization used the Optuna tree-structured Parzen estimator with 100 trials
and rPEHE as the objective. Each trial was evaluated by three-fold
cross-validation stratified by treatment assignment. Within the training
portion of each fold, 20\% of observations were reserved for validation and
early stopping where supported.

After optimization, the selected configuration was fixed across all
evaluation realizations. For IHDP and ACIC, one of the 100 available
realizations was used for tuning and the remaining 99 for evaluation. For
NW-B, NW-D, GM-I, and GM-P, tuning used a separate realization, followed by
evaluation on 20 independently generated realizations.

\subsection{Evaluation Splits and Training}

For each evaluation realization, 30\% of observations were held out as a test
set using a split stratified by treatment assignment. Of the remaining
observations, 20\% were used for validation, resulting in approximately
56\%, 14\%, and 30\% of the data being used for model fitting, validation,
and testing, respectively. All reported metrics were computed exclusively on
the held-out test set and aggregated across realizations.

JETO used validation-based early stopping. The XGBoost components of the
meta-learners similarly used early stopping with a maximum of 1000 boosting
iterations. The released CEVAE, DiffPO, and PO-Flow implementations use fixed
training durations; their numbers of epochs were therefore included in the
hyperparameter search.

\subsection{Monte Carlo Inference}

JETO, DiffPO, and PO-Flow used the same total final inference budget of
\(K=2048\) generated samples per covariate vector. JETO drew all samples from
its learned joint distribution. For DiffPO and PO-Flow, the budget was divided
equally between treatment conditions, with 1024 samples generated for each
of \(W=0\) and \(W=1\). Treatment-specific means were estimated by Monte Carlo
averaging, and CATE was computed as their difference. JETO validation used
\(K=512\) samples to reduce repeated inference cost.

\subsection{Hyperparameter Search Spaces}
\label{app:hyperparameters_spaces}

The following tables report the complete search spaces and fixed
implementation settings used for each method. Hyperparameters were optimized independently for each dataset using 100 Optuna trials with the TPE sampler and three-fold cross-validation. The optimization
objective was rPEHE.

\begin{table}[h]
    \centering
    \small
    \caption{Hyperparameter search space for JETO.}
    \label{tab:jeto_hyperparameters}
    \begin{tabular}{lll}
        \toprule
        Hyperparameter & Search space & Sampling \\
        \midrule
        Batch size
            & \(\{32,64,128\}\) & categorical \\
        Learning rate
            & \([10^{-5},10^{-3}]\) & log-uniform \\
        Number of hidden layers
            & \(\{2,3,4,5\}\) & integer \\
        Hidden dimension
            & \(\{64,128,256,512\}\) & categorical \\
        Activation
            & \(\{\mathrm{ReLU},\mathrm{SiLU}\}\) & categorical \\
        Normalization
            & \(\{\mathrm{none},\mathrm{layer},\mathrm{conditional}\}\)
            & categorical \\
        Dropout
            & \(0\) or \([0.05,0.25]\) & categorical + uniform \\
        Weight decay
            & \(\{0,10^{-6},10^{-5},10^{-4}\}\) & categorical \\
        Time-embedding dimension
            & \(\{8,16\}\) & categorical \\
        Feature-embedding noise
            & \(\{\mathrm{False},\mathrm{True}\}\) & categorical \\
        Number of Fourier frequencies
            & \(\{8,16,32,64\}\) & categorical \\
        Fourier frequency scale
            & \([10^{-2},1]\) & log-uniform \\
        \bottomrule
    \end{tabular}
\end{table}

The JETO architecture was fixed to a fully connected MLP with Fourier
features and sinusoidal time encoding. The Flow Matching path used linear
interpolation with \(t\sim U(0,1)\), and the outcome and treatment components
were equally weighted in the training objective. Training used a maximum of
1000 epochs with validation performed every five epochs. Validation inference
used three RK4 integration steps, whereas final inference used ten steps.
The Monte Carlo budgets were 512 samples for validation and 2048 samples for
final inference.

\begin{table}[h]
    \centering
    \small
    \caption{Hyperparameter search space for the XGBoost-based
    meta-learners. Parameters marked with an asterisk are used only by the
    X-, R-, and DR-learners for propensity-score estimation.}
    \label{tab:learner_hyperparameters}
    \begin{tabular}{lll}
        \toprule
        Hyperparameter & Search space & Sampling \\
        \midrule
        Maximum tree depth
            & \(\{2,\ldots,8\}\) & integer \\
        Learning rate
            & \([10^{-3},0.2]\) & log-uniform \\
        Subsample ratio
            & \([0.5,1.0]\) & uniform \\
        Feature subsample ratio
            & \([0.5,1.0]\) & uniform \\
        Minimum child weight
            & \([10^{-2},20]\) & log-uniform \\
        \(L_1\) regularization
            & \([10^{-3},10]\) & log-uniform \\
        \(L_2\) regularization
            & \([10^{-3},10]\) & log-uniform \\
        Minimum loss reduction (\(\gamma\))
            & \([10^{-3},10]\) & log-uniform \\
        Propensity regularization \(C^\ast\)
            & \([10^{-4},10^{2}]\) & log-uniform \\
        Propensity \(L_1\) ratio\(^{\ast}\)
            & \([0,1]\) & uniform \\
        \bottomrule
    \end{tabular}
\end{table}

For all XGBoost regression components, the maximum number of estimators was
fixed to 1000 and early stopping was applied with a patience of 30 boosting
rounds. The squared-error regression objective was used throughout.
Propensity models required by the X-, R-, and DR-learners were implemented
using elastic-net logistic regression.

\begin{table}[h]
    \centering
    \small
    \caption{Hyperparameter search space for CEVAE.}
    \label{tab:cevae_hyperparameters}
    \begin{tabular}{lll}
        \toprule
        Hyperparameter & Search space & Sampling \\
        \midrule
        Outcome distribution
            & \{Normal, Laplace, Student-\(t\)\} & categorical \\
        Latent dimension
            & \(\{8,16,32\}\) & categorical \\
        Hidden dimension
            & \(\{64,128,256,512\}\) & categorical \\
        Number of layers
            & \(\{2,\ldots,5\}\) & integer \\
        Batch size
            & \(\{32,64,128\}\) & categorical \\
        Learning rate
            & \([10^{-5},10^{-3}]\) & log-uniform \\
        Weight decay
            & \([10^{-6},10^{-3}]\) & log-uniform \\
        Number of epochs
            & \(\{50,100,200,300\}\) & categorical \\
        \bottomrule
    \end{tabular}
\end{table}

CEVAE used 1000 latent Monte Carlo samples for prediction, with the learning
rate decay fixed to one.

\begin{table*}[h]
    \centering
    \small
    \caption{Hyperparameter search spaces for DiffPO and PO-Flow.}
    \label{tab:generative_baseline_hyperparameters}
    \begin{tabular}{llll}
        \toprule
        Model & Hyperparameter & Search space & Sampling \\
        \midrule
        DiffPO / PO-Flow
            & Learning rate
            & \([10^{-5},10^{-3}]\) & log-uniform \\
        DiffPO / PO-Flow
            & Number of layers
            & \(\{2,3,4\}\) & integer \\
        DiffPO / PO-Flow
            & Hidden dimension
            & \(\{64,128,256\}\) & categorical \\
        DiffPO / PO-Flow
            & Batch size
            & \(\{64,128,256\}\) & categorical \\
        DiffPO / PO-Flow
            & Number of epochs
            & \(\{50,100,200,500\}\) & categorical \\
        \midrule
        DiffPO
            & Final diffusion variance \(\beta_{\mathrm{end}}\)
            & \(\{0.1,0.2,0.5\}\) & categorical \\
        DiffPO
            & Propensity learning rate
            & \([10^{-4},10^{-3}]\) & log-uniform \\
        DiffPO
            & Propensity hidden dimension
            & \(\{64,100,128\}\) & categorical \\
        \bottomrule
    \end{tabular}
\end{table*}

For DiffPO, the number of diffusion steps was fixed to 100, with
\(\beta_{\mathrm{start}}=10^{-4}\), a quadratic noise schedule, and a
diffusion embedding dimension of 128. Its auxiliary propensity network was
trained for 1000 epochs with batch size 100 and weight decay \(10^{-4}\).

For PO-Flow, ODE integration used the adaptive Dormand--Prince solver
(DOPRI5) with relative and absolute tolerances of \(10^{-5}\). For final
Monte Carlo estimation, both conditional generative baselines used
1024 samples per treatment arm, corresponding to a total budget of
2048 generated outcomes per covariate vector.

\section{Dataset Details}
\label{app:datasets}

\subsection{Standard and Semi-Synthetic Benchmarks}

The Infant Health and Development Program (IHDP) benchmark
\cite{hill2011bayesian} combines covariates from a randomized study with
simulated treatment assignments and response surfaces. Both
treatment-specific conditional means are available for evaluation. We use
the standard collection of 100 realizations.

The 2016 Atlantic Causal Inference Conference benchmark
\cite{dorie2019automated} combines real covariates with synthetically
generated treatment assignments and potential outcomes. Its realizations
cover heterogeneous data-generating mechanisms of greater complexity than
IHDP. We use a fixed subset of 100 realizations.

NW-B and NW-D correspond to Setups B and D of Nie and Wager
\cite{nie2021quasioracle}, generated using the CausalML simulation suite
\cite{chen2020causalml}. NW-B uses randomized treatment,
\(e(x)=0.5\), with nonlinear response surfaces. NW-D uses a nonconstant
propensity score and substantially different control and treatment response
surfaces. Both provide the exact conditional means, CATE, and propensity
score.

\subsection{Gaussian-Mixture Benchmarks}
\label{app:gaussian_mixtures}

The GM-I and GM-P benchmarks share the same covariate distribution,
treatment-assignment mechanism, and central response surfaces. They differ
only in how the potential-outcome mixture probabilities depend on the
covariates and treatment propensity.

Covariates are sampled as \(X\sim\mathcal{N}(0,I_p)\), and treatment is
assigned according to
\begin{equation}
    e(x)
    =
    P(W=1\mid X=x)
    =
    \sigma\!\left(
        \lambda\sin(x_0-x_1)
    \right),
    \ W\mid X=x
    \sim
    \operatorname{Bernoulli}(e(x)),
    \label{eq:gm_propensity}
\end{equation}
where \(\sigma(a)=(1+\exp(-a))^{-1}\), and \(\lambda\) controls the strength
of treatment selection.

Nonlinear response surfaces are generated using random Fourier features. For
a feature bank \(\mathcal{B}\), we define
\begin{equation}
    r_{\mathcal{B}}(x)
    =
    \sqrt{\frac{2}{M}}
    \sum_{j\in\mathcal{B}}
    a_j
    \cos\!\left(
        \omega_j^\top x+\phi_j
    \right),
    \label{eq:gm_rff}
\end{equation}
where \(a_j\sim\mathcal{N}(0,1)\) and
\(\phi_j\sim\mathcal{U}(0,2\pi)\). Each frequency vector \(\omega_j\) is
nonzero only on a randomly selected subset of covariates, producing
interactions of different orders. Conditional on a support of size \(s_j\),
its nonzero entries are sampled with variance proportional to \(1/s_j\).

Three independent feature banks define a common prognostic component \(g(x)\)
and treatment-specific components \(u_0(x)\) and \(u_1(x)\). The central
response surfaces are
\begin{equation}
    c_0(x)=g(x)+u_0(x),
    \ 
    c_1(x)=g(x)+u_1(x).
    \label{eq:gm_centers}
\end{equation}
The shared component induces structural similarity between treatment arms,
while the arm-specific components produce nonlinear treatment-effect
heterogeneity.

For each treatment \(w\), a mixture indicator is sampled as
\(M_w\mid X=x\sim\operatorname{Bernoulli}(\pi_w(x))\), and the corresponding
potential outcome is
\begin{equation}
    Y(w)
    =
    c_w(x)
    +
    \Delta(2M_w-1)
    +
    \varepsilon_w,
    \ \varepsilon_w\sim\mathcal{N}(0,\sigma_Y^2).
    \label{eq:gm_outcome}
\end{equation}
Consequently, the conditional potential-outcome density is
\begin{align}
    p(y\mid x,W=w)
    &=
    [1-\pi_w(x)]
    \mathcal{N}\!\left(
        y;\,c_w(x)-\Delta,\sigma_Y^2
    \right)
    \nonumber\\
    &\quad+
    \pi_w(x)
    \mathcal{N}\!\left(
        y;\,c_w(x)+\Delta,\sigma_Y^2
    \right).
    \label{eq:gm_density}
\end{align}
Its conditional mean is
\begin{equation}
    \mu_w(x)
    =
    c_w(x)+\Delta[2\pi_w(x)-1],
    \label{eq:gm_mean}
\end{equation}
and the true CATE is
\begin{equation}
    \tau(x)
    =
    u_1(x)-u_0(x)
    +
    2\Delta[\pi_1(x)-\pi_0(x)].
    \label{eq:gm_cate}
\end{equation}

In \textbf{GM-I}, the mixture probabilities are independent of the treatment
propensity and identical between treatment arms:
\begin{equation}
    \pi_0(x)=\pi_1(x)=\frac{1}{2}.
\end{equation}
The conditional mixtures are therefore symmetric around their central
surfaces, giving \(\mu_w(x)=c_w(x)\) and
\(\tau(x)=u_1(x)-u_0(x)\). GM-I tests recovery of nonlinear CATE and bimodal
outcome distributions without coupling outcome modality to treatment
assignment.

In \textbf{GM-P}, the central surfaces and propensity score remain unchanged,
but the mixture probabilities are
\begin{equation}
    \pi_0(x)
    =
    \sigma(-\alpha),
    \ 
    \pi_1(x)
    =
    \sigma\!\left(
        \alpha+\rho\,\operatorname{logit}e(x)
    \right).
    \label{eq:gmp_mixture_prob}
\end{equation}
Here, \(\alpha\) controls baseline mixture asymmetry and \(\rho\) controls the
strength of coupling between the treatment propensity and the treated-outcome
mixture weight. GM-P is a mechanism-isolation benchmark: it tests whether
joint modeling can exploit structure shared by treatment assignment and
outcome modality.

This construction does not introduce unobserved confounding. Treatment
assignment is sampled independently of the mixture indicators and outcome
noise conditional on the observed covariates; therefore,
\(\{Y(0),Y(1)\}\perp W\mid X\) continues to hold.

Both Gaussian-mixture benchmarks use \(n=1000\) observations and \(p=10\)
covariates. Each treatment-specific central surface contains 100 Fourier
components: 75 shared between treatment arms and 25 treatment-specific
components. The remaining parameters are
\begin{equation}
    \Delta=0.5,
    \ 
    \sigma_Y=0.2,
    \ 
    \lambda=2.5,
    \ 
    \alpha=0.5,
    \ 
    \rho=1.
\end{equation}
The Fourier-feature realization is fixed across repetitions, whereas the
covariates, treatment assignments, mixture indicators, and outcome noise are
resampled independently. Repetitions therefore represent independent samples
from a fixed data-generating process rather than different response surfaces.

\section{Additional Evaluation Metrics and PO-RMSE Results}
\label{app:additional_metrics}

In addition to the rPEHE reported in the main paper, we consider absolute
Precision in Estimation of Heterogeneous Effect (PEHE), treatment-specific
response-surface reconstruction, and propensity-score recovery. Absolute PEHE
is defined as
\begin{equation}
    \mathrm{PEHE}
    =
    \sqrt{
        \frac{1}{n}
        \sum_{i=1}^{n}
        \left(
            \hat\tau(x_i)-\tau(x_i)
        \right)^2
    }.
    \label{eq:pehe}
\end{equation}
The rPEHE used as the primary metric in the main paper normalizes this quantity
by the root mean square magnitude of the true treatment effect.

When both treatment-specific response surfaces are available, their
reconstruction accuracy is measured as
\begin{equation}
    \mathrm{RMSE}_{w}
    =
    \sqrt{
        \frac{1}{n}
        \sum_{i=1}^{n}
        \left(
            \hat\mu_w(x_i)-\mu_w(x_i)
        \right)^2
    },
    \ w\in\{0,1\},
    \label{eq:potential_outcome_rmse}
\end{equation}
and summarized by
\begin{equation}
    \mathrm{PO\text{-}RMSE}
    =
    \frac{1}{2}
    \left(
        \mathrm{RMSE}_0+
        \mathrm{RMSE}_1
    \right).
    \label{eq:po_rmse}
\end{equation}
Unlike rPEHE, PO-RMSE is not normalized by the outcome scale and is therefore
used as a diagnostic of response-surface reconstruction rather than for
comparisons across datasets with different outcome scales.

For datasets with a known treatment-assignment mechanism, propensity recovery
is evaluated using
\begin{equation}
    \mathrm{RMSE}_{e}
    =
    \sqrt{
        \frac{1}{n}
        \sum_{i=1}^{n}
        \left(
            \hat e(x_i)-e(x_i)
        \right)^2
    }.
    \label{eq:propensity_rmse}
\end{equation}
For \(W\mid X=x\sim\operatorname{Bernoulli}(e(x))\), this metric corresponds
to the reducible component of the expected Brier loss because
\begin{equation}
    \mathbb{E}
    \left[
        \left(W-\hat e(x)\right)^2
        \mid X=x
    \right]
    =
    e(x)[1-e(x)]
    +
    \left[\hat e(x)-e(x)\right]^2.
    \label{eq:brier_decomposition}
\end{equation}

The PO-RMSE comparison includes methods whose standard output provides both
\(\hat\mu_0(x)\) and \(\hat\mu_1(x)\). The X- and R-learners, which primarily
estimate treatment effects rather than reconstructing both response surfaces,
are therefore omitted.

\begin{table}[h]
\centering
\caption{Comparison of PO-RMSE across datasets. Values are reported as means with standard deviations over experimental repetitions; the best mean for each dataset is shown in bold. An asterisk denotes a statistically significant difference from the best-mean method within the same dataset according to a two-sided paired Wilcoxon signed-rank test with Holm correction across methods ($p_{\mathrm{adj}} < 0.05$).}
\label{tab:po-rmse-comparison}
{\setlength{\tabcolsep}{4pt}%
\footnotesize
\begin{tabular}{lcccccc}
\toprule
Method & IHDP & ACIC & GM-I & GM-P & NW-B & NW-D \\
\midrule
JETO & \textbf{0.838}{\scriptsize$\pm$0.841} & 0.979$^{*}${\scriptsize$\pm$0.375} & \textbf{0.399}{\scriptsize$\pm$0.022} & \textbf{0.407}{\scriptsize$\pm$0.021} & 0.663$^{*}${\scriptsize$\pm$0.206} & 0.369{\scriptsize$\pm$0.058} \\
PO-Flow & 1.902$^{*}${\scriptsize$\pm$3.075} & 1.238$^{*}${\scriptsize$\pm$0.361} & 0.420$^{*}${\scriptsize$\pm$0.025} & 0.429$^{*}${\scriptsize$\pm$0.030} & \textbf{0.502}{\scriptsize$\pm$0.041} & \textbf{0.350}{\scriptsize$\pm$0.029} \\
DiffPO & 9.428$^{*}${\scriptsize$\pm$13.975} & 2.889$^{*}${\scriptsize$\pm$0.915} & 1.414$^{*}${\scriptsize$\pm$1.526} & 2.087$^{*}${\scriptsize$\pm$0.835} & 1.475$^{*}${\scriptsize$\pm$1.040} & 1.934$^{*}${\scriptsize$\pm$0.836} \\
CEVAE & 2.125$^{*}${\scriptsize$\pm$3.123} & 2.757$^{*}${\scriptsize$\pm$0.708} & 0.474$^{*}${\scriptsize$\pm$0.024} & 0.496$^{*}${\scriptsize$\pm$0.030} & 0.710$^{*}${\scriptsize$\pm$0.045} & 0.541$^{*}${\scriptsize$\pm$0.056} \\
T-Learner & 1.611$^{*}${\scriptsize$\pm$2.395} & \textbf{0.824}{\scriptsize$\pm$0.377} & 0.444$^{*}${\scriptsize$\pm$0.025} & 0.468$^{*}${\scriptsize$\pm$0.020} & 0.630$^{*}${\scriptsize$\pm$0.068} & 0.441$^{*}${\scriptsize$\pm$0.031} \\
S-Learner & 2.149$^{*}${\scriptsize$\pm$3.372} & 0.986$^{*}${\scriptsize$\pm$0.327} & 0.421$^{*}${\scriptsize$\pm$0.024} & 0.486$^{*}${\scriptsize$\pm$0.018} & 0.592$^{*}${\scriptsize$\pm$0.029} & 0.638$^{*}${\scriptsize$\pm$0.043} \\
DR-Learner & 1.488$^{*}${\scriptsize$\pm$1.940} & 1.073$^{*}${\scriptsize$\pm$0.375} & 0.511$^{*}${\scriptsize$\pm$0.024} & 0.559$^{*}${\scriptsize$\pm$0.024} & 0.711$^{*}${\scriptsize$\pm$0.078} & 0.552$^{*}${\scriptsize$\pm$0.050} \\
\bottomrule
\end{tabular}
}
\end{table}

JETO achieves the lowest mean PO-RMSE on IHDP, GM-P, and GM-I. PO-Flow
performs best on NW-D and NW-B, while the T-learner obtains the lowest error on
ACIC. These results broadly follow the rPEHE comparison on IHDP and the two
Gaussian-mixture benchmarks. On NW-D, the two Flow Matching methods perform
similarly, whereas PO-Flow has a clearer advantage on NW-B. Thus, joint
modeling does not uniformly improve reconstruction of both response surfaces
across all data-generating mechanisms.

\section{Additional Ablation and Diagnostic Studies}
\label{app:additional_studies}

\subsection{Joint versus Conditional Modeling}
\label{app:joint_vs_conditional}

To isolate the effect of generating treatment assignment jointly with the
outcome, we compare JETO with an architecture-matched conditional variant that
models \(p(Y\mid X,W)\). The two variants use essentially identical model
capacity and the same total Monte Carlo budget of \(K=2048\) samples per
covariate vector.

The comparison uses 20 paired realizations of GM-I and GM-P generated
independently from those used in the main benchmark. The same data splits,
training seeds, and sampling seeds are used for the two variants within each
realization. Consequently, the absolute JETO results need not coincide with
the main benchmark; the comparison of interest is the paired difference
between the joint and conditional formulations.

As reported in Table~\ref{tab:joint_cond_rpehe}, the conditional formulation
is slightly better on GM-I, where the outcome-mixture probabilities are
independent of treatment propensity, but its confidence interval for the
paired difference includes zero. On GM-P, joint modeling reduces mean rPEHE
from \(0.6273\) to \(0.5834\). The conditional variant has approximately 
7.5\% higher mean rPEHE than joint JETO.

To determine whether this improvement results from uniformly more accurate
reconstruction of the individual response surfaces,
Table~\ref{tab:joint_cond_mu} reports the RMSE of
\(\hat\mu_0(x)\) and \(\hat\mu_1(x)\). The two formulations achieve similar
accuracy for the individual conditional means. On GM-P, conditional JETO is
slightly more accurate for \(\mu_0\), whereas joint JETO is slightly more
accurate for \(\mu_1\); neither difference is large.

\begin{table}[h]
\centering
\caption{RMSE of the treatment-specific conditional mean estimates for the
joint and conditional JETO formulations.}
\label{tab:joint_cond_mu}
\begin{tabular}{lcccc}
\toprule
& \multicolumn{2}{c}{\(\mu_0\) RMSE}
& \multicolumn{2}{c}{\(\mu_1\) RMSE} \\
\cmidrule(lr){2-3}
\cmidrule(lr){4-5}
Dataset & Joint & Conditional & Joint & Conditional \\
\midrule
GM-I
& \textbf{0.4005} & 0.4005
& 0.3906 & \textbf{0.3736} \\
GM-P
& 0.4000 & \textbf{0.3922}
& \textbf{0.4097} & 0.4212 \\
\bottomrule
\end{tabular}
\end{table}

CATE accuracy depends not only on the marginal accuracy of the two response
surfaces but also on the relationship between their errors. Defining
\(\varepsilon_w(x)=\hat\mu_w(x)-\mu_w(x)\), the CATE error is
\begin{equation}
    \hat\tau(x)-\tau(x)
    =
    \varepsilon_1(x)-\varepsilon_0(x).
    \label{eq:cate_error_decomposition}
\end{equation}
Thus, models with similar RMSE for \(\mu_0\) and \(\mu_1\) can differ in CATE
accuracy when the errors of the two surfaces have different dependence
structure. The GM-P results suggest that joint modeling improves the coherence
of the treatment-specific estimates when their difference is used to form
CATE, rather than uniformly reducing both response-surface errors.

The contrast between GM-I and GM-P is consistent with the intended role of
joint modeling. In GM-I, outcome modality is independent of the assignment
mechanism. In GM-P, the treated-outcome mixture weight depends on the
propensity through
\(\pi_1(x)=\sigma(\alpha+\rho\operatorname{logit}e(x))\). A conditional model
can represent this dependence through \(X\), but its objective does not
explicitly learn \(p(W\mid X)\). The advantage observed only on GM-P therefore
provides a controlled illustration of when the additional assignment signal
can improve CATE estimation.

\subsection{Gradient Interaction Analysis}
\label{app:gradient_analysis}

Joint modeling requires the shared network parameters to support both the
outcome and treatment components of the Flow Matching objective. We therefore
measure whether their optimization signals are aligned, conflicting, or
strongly imbalanced. Let
\(g_Y=\nabla_\theta\mathcal{L}_Y\) and
\(g_W=\nabla_\theta\mathcal{L}_W\) denote the gradients of the two coordinate
losses with respect to the shared parameters. We monitor
\begin{equation}
    \cos(g_Y,g_W)
    =
    \frac{g_Y^\top g_W}
    {\lVert g_Y\rVert\,\lVert g_W\rVert},
    \ 
    R_{\mathrm{grad}}
    =
    \frac{\lVert g_Y\rVert}{\lVert g_W\rVert}.
    \label{eq:gradient_diagnostics}
\end{equation}
A cosine near zero indicates approximately orthogonal update directions,
while a norm ratio near one indicates that neither component systematically
dominates by gradient magnitude.

\begin{figure}[H]
    \centering
    \includegraphics[width=\linewidth]{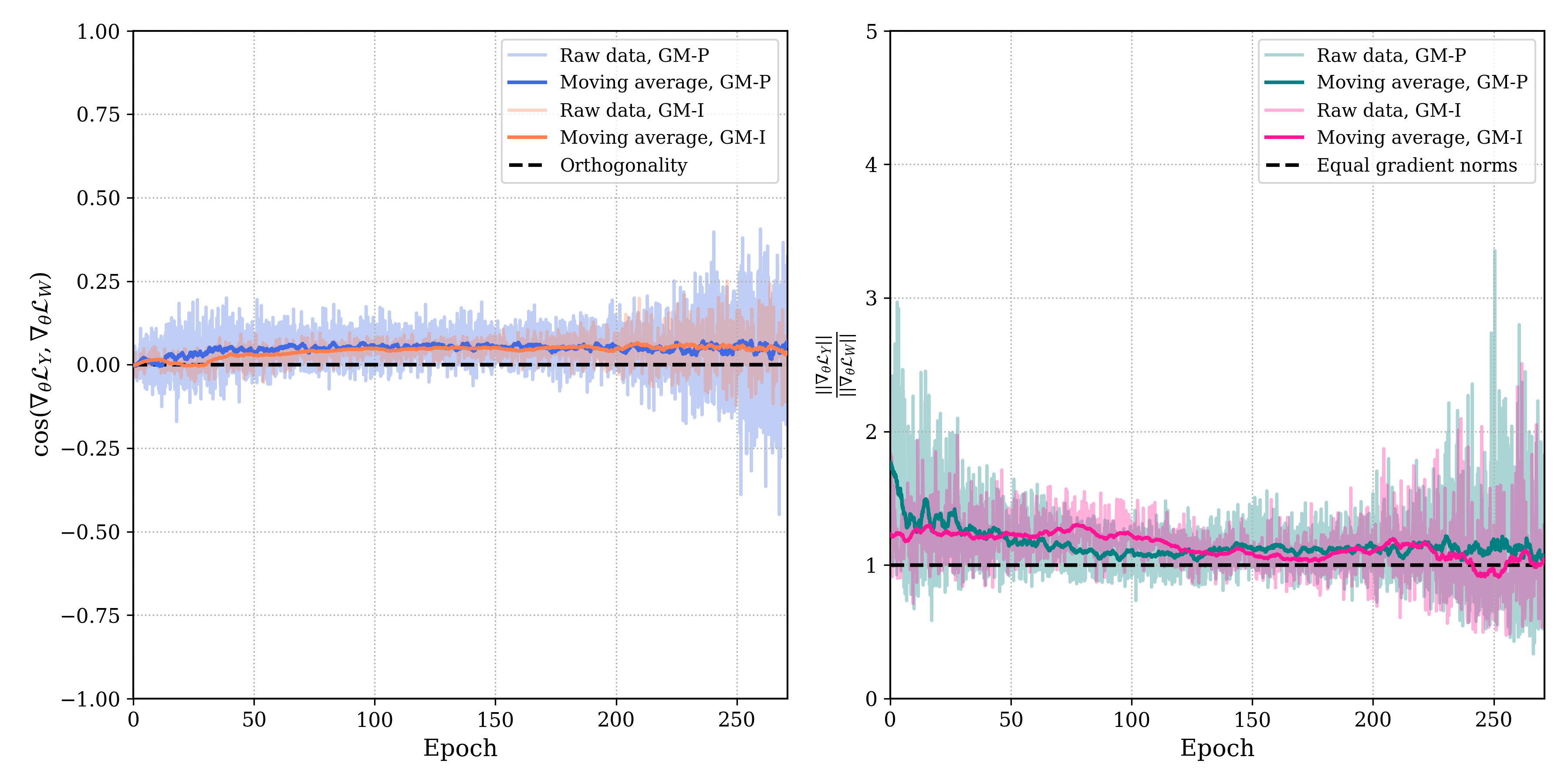}
    \caption{Interaction between the outcome and treatment-assignment gradients
    during JETO training on GM-I and GM-P, aggregated over 20 independent
    realizations. Left: gradient cosine similarity. Right: ratio of gradient
    norms. Solid curves show moving averages; lighter curves show unsmoothed
    trajectories.}
    \label{fig:gradient_interaction}
\end{figure}

Interaction between the outcome and treatment-assignment gradients are depicted in Fig.~\ref{fig:gradient_interaction}. 
For both datasets, the gradient cosine remains close to zero throughout
training, with median values of \(0.037\) for GM-I and \(0.047\) for GM-P.
The two components therefore provide largely distinct rather than redundant
optimization signals. Their magnitudes are closely matched: the median
gradient-norm ratio is \(0.961\) on GM-I and \(0.997\) on GM-P, and the
smoothed trajectories remain near unity over most of training.

Local gradient conflict occurs in both settings and is more persistent on
GM-P. During late training, approximately \(38.2\%\) of shared-parameter
updates have negative cosine on GM-P, compared with \(29.9\%\) on GM-I.
Strong negative alignment remains uncommon, occurring in \(5.7\%\) and
\(0.1\%\) of late-phase updates, respectively. Thus, the propensity-linked
structure does not make the objectives identical or uniformly aligned.
Instead, treatment and outcome learning provide near-orthogonal signals of
similar scale that occasionally compete without persistent strong
interference.

\subsection{Monte Carlo Budget and Numerical Integration}
\label{app:mc_solver_ablation}

\begin{figure}[H]
    \centering
    \includegraphics[width=\linewidth]{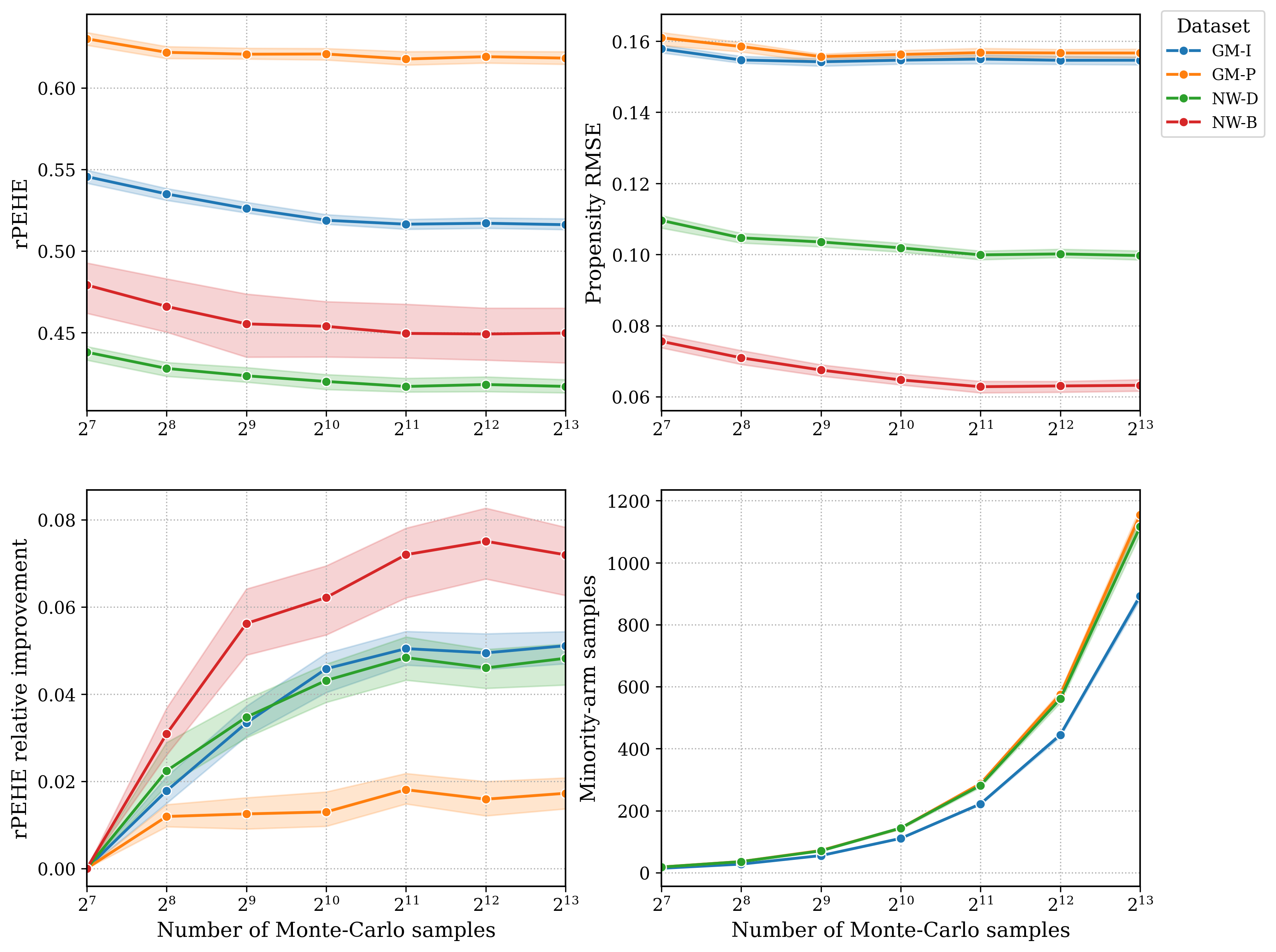}
    \caption{Sensitivity of JETO inference to the Monte Carlo budget \(K\),
    averaged over 20 realizations per dataset. Top left: rPEHE. Top right:
    propensity-score RMSE. Bottom left: relative rPEHE improvement from
    \(K=128\). Bottom right: mean number of generated minority-arm samples for
    observations with \(e(x)<0.1\) or \(e(x)>0.9\). NW-B is omitted from the
    last panel because \(e(x)=0.5\). Shading indicates variability across
    realizations.}
    \label{fig:mc_budget}
\end{figure}

JETO estimates treatment-specific means and propensity scores from samples of
the learned joint distribution. We evaluate sensitivity to the total Monte
Carlo budget
\begin{equation}
    K\in\{128,256,512,1024,2048,4096,8192\}.
\end{equation}
The experiment uses 20 independent realizations of NW-B, NW-D, GM-I, and GM-P,
with one fitted model per realization. For each test observation,
\(K_{\max}=8192\) samples are generated once, and smaller budgets use nested
prefixes of the same sample sequence. Comparisons therefore hold the fitted
model, test observations, initial noise, and generated trajectories fixed.
Sensitivity of JETO inference to the Monte Carlo budget is depicted in Fig.~\ref{fig:mc_budget}.

Increasing \(K\) consistently improves CATE estimation, with most of the
reduction in rPEHE occurring before \(K=2048\). The effect is strongest on
NW-B, smaller on NW-D and GM-I, and weakest on GM-P. Propensity estimation is
less sensitive once several hundred samples are available.

Because treatment assignment is generated jointly with outcome, only a
fraction of the samples contributes to the conditional mean of the minority
treatment arm. Increasing \(K\) therefore increases the effective sample size
for the rarer potential outcome. At \(K=2048\), observations in poor-overlap
regions receive hundreds of minority-arm samples on average, while further
increases yield only small rPEHE improvements. We therefore use \(K=2048\)
for final inference and \(K=512\) for validation.

We additionally compare Euler and classical fourth-order Runge--Kutta (RK4)
integration on IHDP and NW-D over 30 independent realizations per dataset.
The fitted model, Monte Carlo samples, and initial noise are held fixed across
solver configurations. At equal step counts, RK4 consistently yields lower
PEHE and rPEHE than Euler. Increasing RK4 from 10 to 20 or 50 steps produces
essentially no further improvement while increasing inference time. Five-step
RK4 is already close to the 10-step solution, but ten steps track the 50-step
reference more closely, particularly on IHDP. Final inference therefore uses
ten RK4 steps, whereas validation uses three steps to reduce repeated cost.

\subsection{Flow Matching versus Diffusion}
\label{app:fm_vs_diffusion}

The joint JETO formulation is not intrinsically tied to Flow Matching. We
therefore compare the main implementation with a diffusion-based variant that
learns the same joint distribution \(p(Y,W\mid X)\). The comparison uses
20 fresh paired realizations of GM-I and GM-P, distinct from the main
benchmark realizations.

Both processes use the same broad MLP search space and are optimized
independently using 100-trial Optuna TPE studies with the same random seed.
The search covers network depth and width, batch size, learning rate,
activation, normalization, dropout, weight decay, time embedding, Fourier
features, and generated-state embedding. Both variants use standardized
outcomes, hard treatment targets \(-1/+1\), and the same treatment-loss
weight. Flow Matching uses linear interpolation with uniform time sampling;
diffusion uses a cosine DDPM schedule with epsilon prediction.

Computational budgets are matched by network evaluations. Validation uses
three RK4 steps for Flow Matching, corresponding to 12 vector-field
evaluations, and 12 ancestral denoising updates for diffusion; both use
\(K=512\). Final inference uses ten RK4 steps (40 evaluations) or 40 diffusion
updates, respectively, with \(K=2048\). Paired evaluation uses identical data
splits, training seeds, and sampling seeds.

\begin{table}[h]
\centering
\caption{Hyperparameter-search behavior of Flow Matching and diffusion.
Values summarize validation rPEHE over 100 Optuna trials per process and
dataset.}
\label{tab:fm_diff_search}
\begin{tabular}{llrrrr}
\toprule
Dataset & Process & Best & Median & IQR & Trials \(>10\) \\
\midrule
GM-P & Flow Matching & \textbf{0.5859} & 0.6482 & 0.0933 & 0/100 \\
GM-P & Diffusion     & 0.6980 & 0.8577 & 66.9795 & 34/100 \\
GM-I & Flow Matching & \textbf{0.5535} & 0.6115 & 0.0694 & 0/100 \\
GM-I & Diffusion     & 0.5843 & 0.7250 & 98.3274 & 36/100 \\
\bottomrule
\end{tabular}
\end{table}

Flow Matching remains stable throughout the search: all sampled
configurations achieve validation rPEHE below one. Diffusion exhibits a much
more irregular landscape, with 34--36\% of trials producing rPEHE above ten
and many configurations exceeding 100. This difference is visible in the
first ten startup trials, which use identical hyperparameter configurations
for both processes. Flow Matching ranges from \(0.630\) to \(0.992\) on GM-P
and from \(0.590\) to \(0.946\) on GM-I, whereas diffusion ranges from
\(36.0\) to \(206.8\) and from \(53.8\) to \(189.4\), respectively. The
instability therefore cannot be attributed solely to diverging adaptive TPE
proposals.

\begin{table}[h]
\centering
\caption{Final rPEHE comparison between independently optimized Flow Matching
and diffusion implementations of JETO. Paired differences are diffusion minus
Flow Matching; positive values favor Flow Matching.}
\label{tab:fm_diff_test}
{\setlength{\tabcolsep}{3pt}%
\small
\begin{tabular}{lccccc}
\toprule
Dataset
& Flow Matching
& Diffusion
& Relative increase
& Mean paired difference
& Paired difference 95\% CI \\
\midrule
GM-P
& \textbf{0.5970}
& 0.7096
& +18.9\%
& +0.1126
& [0.0885,\;0.1367] \\
GM-I
& \textbf{0.5434}
& 0.6036
& +11.1\%
& +0.0603
& [0.0322,\;0.0884] \\
\bottomrule
\end{tabular}
}
\end{table}

Flow Matching achieves lower rPEHE on all 20 paired GM-P realizations and on
17 of 20 GM-I realizations. The same direction is observed for PEHE,
potential-outcome reconstruction, CATE \(R^2\), and propensity estimation.
Mean propensity RMSE decreases from \(0.1786\) to \(0.1429\) on GM-P and from
\(0.1891\) to \(0.1616\) on GM-I.

These results show that the joint formulation can be instantiated with either
generative process, but the choice has a substantial practical effect. Under
the matched search and inference budgets considered here, Flow Matching
provides a smoother hyperparameter landscape and more accurate final CATE
estimates. It is therefore retained as the default JETO implementation.

\subsection{Propensity-Score Recovery}
\label{app:propensity_recovery}

The density-recovery experiment in Section~\ref{sec:density_results} also
evaluates treatment propensity on the GM-P benchmark with increased mixture
separation and a continuously relaxed treatment coordinate. We compare the
Monte Carlo and density-integration estimators defined in
Section~\ref{sec:implementation_details} against the known propensity for
the same low-, intermediate-, and high-propensity regions.

\begin{table}[h]
\centering
\caption{Propensity recovery on GM-P, measured by \(\mathrm{RMSE}_e\) in
each propensity region. Entries are mean \(\pm\) standard deviation; lower
is better.}
\label{tab:propensity_density}
\begin{tabular}{lccc}
\toprule
Estimator & Low & Middle & High \\
\midrule
Monte Carlo &
0.0533 {\scriptsize $\pm$ 0.0055} &
\textbf{0.0932} {\scriptsize $\pm$ 0.0117} &
0.0408 {\scriptsize $\pm$ 0.0041} \\
Density integral &
\textbf{0.0488} {\scriptsize $\pm$ 0.0049} &
0.0955 {\scriptsize $\pm$ 0.0124} &
\textbf{0.0385} {\scriptsize $\pm$ 0.0040} \\
\bottomrule
\end{tabular}
\end{table}

For numerical density evaluation, the relaxed treatment coordinate is
integrated over \([-3,0]\) for control and \([0,3]\) for treatment using
48-point Gauss--Legendre quadrature. Class masses are obtained by trapezoidal
integration over the finite outcome grids and normalized by their sum to
compensate for omitted probability mass. The Monte Carlo estimator uses
\(K=2048\) joint samples per covariate vector.

The two estimators yield similar accuracy. Integration has slightly lower
RMSE in the low- and high-propensity regions, whereas Monte Carlo sampling
has a marginal advantage in the intermediate region. This agreement
indicates that the density representation and generated samples encode
similar treatment probabilities. Monte Carlo estimation also applies to the
hard treatment codes used in the main benchmark, for which direct continuous
density integration is unavailable.

\end{document}